%% file: main.tex
\documentclass[10pt,twocolumn,letterpaper]{article}

\usepackage[pagenumbers]{cvpr} 

\usepackage[table]{xcolor}

\definecolor{cvprblue}{rgb}{0.21,0.49,0.74}
\usepackage[pagebackref,breaklinks,colorlinks,allcolors=cvprblue]{hyperref}

\def\confName{CVPR}
\def\confYear{2027}

\title{Reason Slowly, Drive Fast: Distilling Explicit Reasoning into Latent Tokens for End-to-End Driving}

\author{
Yifeng Xiong$^{1,2,*}$ \quad
Chenxi Lin$^{3,*}$ \quad
Feng Qiao$^{2,4,*}$ \quad
Wei Liu$^{2}$ \\
Yikai Wang$^{2}$ \quad
Xiaohui Xie$^{1}$ \quad
Xianming Liu$^{2}$ \quad
Hang Zhang$^{2}$ \\[0.3em]
$^{1}$University of California, Irvine \quad
$^{2}$XPeng Motors \\
$^{3}$Waymo LLC \quad
$^{4}$Washington University in St. Louis \\[0.3em]
{\small $^{*}$Work done at XPeng Motors.}
}

\begin{document}

\providecommand{\methodname}{\textsc{RIDE}}

\twocolumn[{%
\renewcommand\twocolumn[1][]{#1}%
\maketitle
\begin{center}
    \centering
    \captionsetup{type=figure}
    \includegraphics[width=0.94\textwidth]{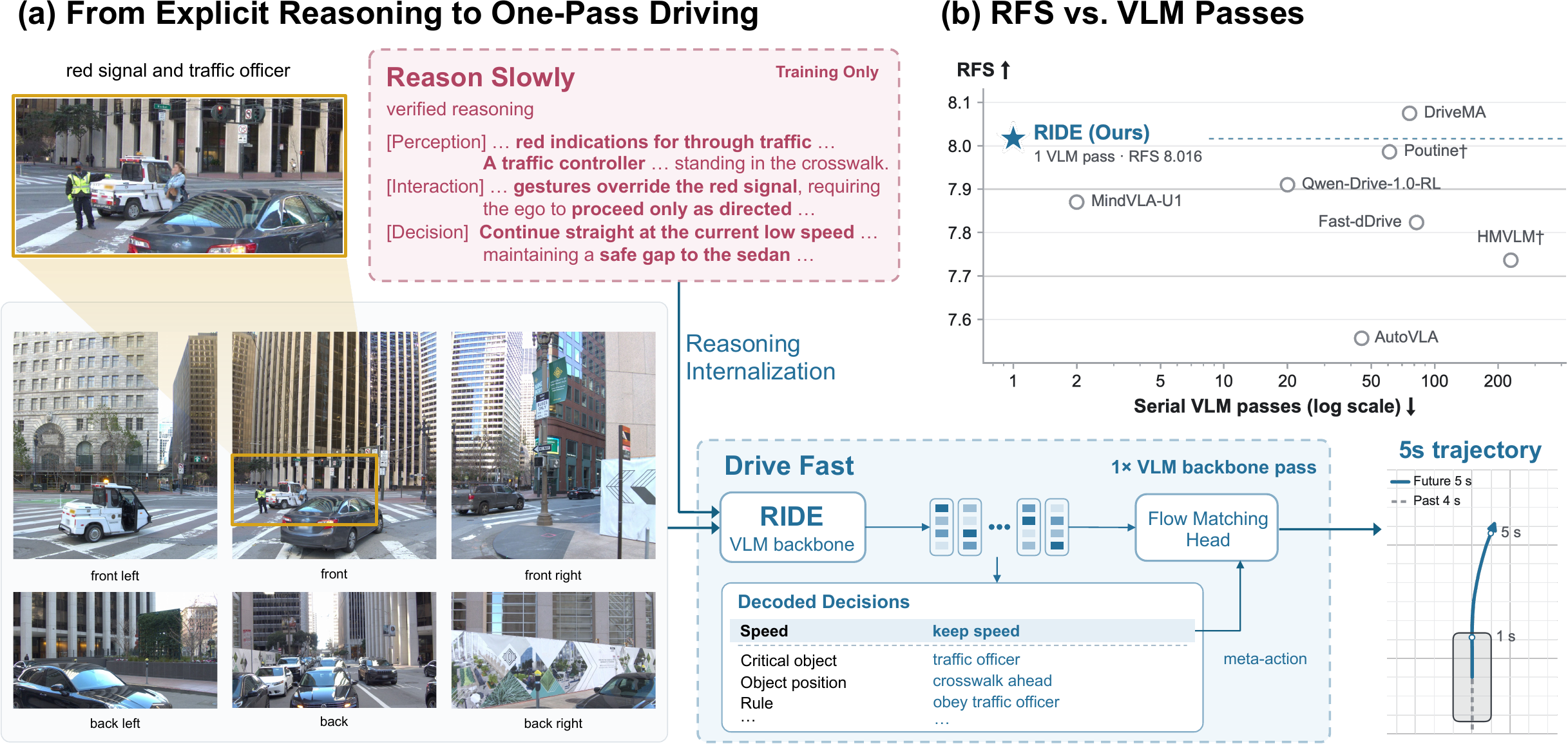}
    \captionof{figure}{Overview of \methodname{}.
    Explicit reasoning is internalized into latent decision states during training to guide trajectory prediction at inference.
    On WOD-E2E, \methodname{} achieves an RFS of 8.016 with a single VLM backbone pass per planning step.}
    \label{fig:teaser}
\end{center}%
}]

\input{sec/0_abstract}

\input{sec/1_intro}
\input{sec/2_related_work}
\input{sec/3_methodology}
\input{sec/4_experiment}

\input{sec/5_conclusion}
{
    \small
    \bibliographystyle{ieeenat_fullname}
    \bibliography{main}
}

\input{sec/X_suppl}

\end{document}

%% file: sec/0_abstract.tex
\begin{abstract}
Reasoning can improve end-to-end driving in rare and ambiguous scenarios, but placing explicit reasoning on the inference path introduces sequential computation that is undesirable for latency-sensitive deployment.
We present RIDE (\textbf{R}easoning \textbf{I}nternalization through \textbf{D}istillation for \textbf{E}fficient Driving), a framework that internalizes explicit reasoning into latent decision tokens, preserving its benefits for planning without generating reasoning traces at inference.
RIDE employs two structurally identical VLM paths that differ in their access to reasoning.
The slow path processes driving context together with verified reasoning text, compressing this information into latent decision tokens that serve as the semantic interface to the lightweight downstream modules.
We then freeze the slow path and initialize the fast path from its weights.
Through self-distillation, the fast path learns to match the slow path's latent decision tokens using driving inputs alone.
At inference, the fast path requires only one serial VLM backbone pass, while lightweight downstream modules reuse the latent state for trajectory generation.
On WOD-E2E, our 2B model achieves a test Rater Feedback Score of 8.0163, placing it among the strongest reported methods while maintaining substantially lower inference latency. 
Controlled analyses further show that explicit reasoning improves planning and the effectiveness of reasoning internalization. 
These results suggest that explicit reasoning need not remain on the inference path to benefit long-tail driving.
\end{abstract}

%% file: sec/1_intro.tex
\section{Introduction}
\label{sec:intro}

A correct driving decision is useful only if it arrives in time. 
Meeting this requirement is particularly challenging in rare and ambiguous situations: a blocked lane may call for waiting instead of overtaking, while a pedestrian's hesitation can change whether to proceed or yield. 
End-to-end driving models have made substantial progress in integrating perception and planning~\cite{hu2023planning,jiang2023vad,Weng2024paradrive, hu2022st, jia2025drivetransformer}. 
However, these long-tail scenarios remain challenging because the right action often depends on semantic factors that trajectory supervision captures weakly.
A demonstrated trajectory reveals what the vehicle did, but not explicitly which agent mattered, which rule applied, or which risk justified that decision. 
Learning robust behavior in these cases therefore calls for richer supervision of the decision process, without exceeding the tight inference budget of on-vehicle deployment.

Recent vision-language-action (VLA) models incorporate explicit language reasoning into end-to-end driving, using it to connect scene understanding with driving decisions~\cite{hwang2024emma,zhou2026autovla,wang2025alpamayo}.
Such reasoning makes otherwise implicit decision factors explicit, such as the critical agent, relevant traffic rule, interaction risk, and intended maneuver.
However, generating reasoning at inference time can introduce substantial latency, as autoregressive decoding requires sequential computation before an action can be produced.
Parallel iterative decoders can reduce the dependence on reasoning length, but typically replace token-wise decoding with multiple refinement steps, each requiring another backbone evaluation~\cite{hu2026flashdlm, zhang2026fast, nie2026large}.
Recent methods address this overhead through adaptive reasoning~\cite{zhou2026autovla,luo2025adathinkdrive}, compact meta actions~\cite{zheng2026drivema}, and latent reasoning representations~\cite{tan2025latent,lu2026xiaomi}.
Instead of further reducing the cost of inference-time reasoning, we ask a different question: can a driving model recover the decision state induced by explicit reasoning directly from driving observations alone?

Our key insight is that much of the planning benefit of explicit reasoning can be retained in the internal decision state it induces, without requiring the reasoning trace to be generated at inference.
We therefore formulate this as a representation-transfer problem: learning a decision state conditioned on privileged reasoning during training and recovering that state from driving observations alone.
This perspective builds on learning with privileged information and implicit chain-of-thought distillation, where training-only signals guide models that must operate without them at inference~\cite{chen2020learning,deng2023implicit}.
In end-to-end driving, however, the transferred representation must not only capture decision-relevant semantics but also directly support continuous trajectory generation.

We introduce \methodname{} (\textbf{R}easoning \textbf{I}nternalization through \textbf{D}istillation for \textbf{E}fficient Driving), a framework that transfers reasoning-conditioned decision states into an observation-only driving policy.
During training, a slow path compresses the driving context and verified language reasoning into a small set of latent decision tokens that directly support trajectory prediction. 
We then freeze this slow path and train a matched fast path to recover the same latent state from deployment-available inputs alone. 
In this way, the model itself provides the target for distillation: the fast path learns from the decision state induced by explicit reasoning.
At inference, the fast path computes the latent decision tokens in a single VLM backbone forward pass over the input sequence.
These tokens are then reused by a lightweight canonical decoder and flow-matching head to generate the future trajectory.
No backbone evaluation is repeated for reasoning or action generation, which removes the sequential computation that dominates latency.

We evaluate \methodname{} on the Waymo Open Dataset for End-to-End Driving (WOD-E2E), a benchmark targeting challenging long-tail driving scenarios~\cite{xu2026wod}.
Our 2B model achieves a test Rater Feedback Score (RFS) of 8.0163 with a single serial VLM backbone pass, demonstrating competitive planning performance among recent VLA-based driving methods.
On a single RTX PRO 6000, \methodname{} requires only 103.2 ms per planning step, substantially reducing inference latency compared with existing reasoning-based driving systems.
Controlled ablations confirm the benefit of reasoning-conditioned training and show that latent alignment and slow-path initialization are important for effective transfer. Together, these results indicate a favorable trade-off between driving performance and inference efficiency.

We summarize our main contributions as follows:
\begin{itemize}
    \item \textbf{Learning decision representations from reasoning.}
    We use verified language reasoning to learn compact latent decision tokens, jointly supervised by structured driving decisions and future trajectories.
    These tokens serve as the only VLM representations accessible to the trajectory head, encouraging them to capture information relevant to planning.

    \item \textbf{Transferring reasoning into an observation-only policy.}
    We first learn the decision tokens with explicit reasoning, then train a matched model to recover them directly from driving observations.
    By aligning the two representations and stopping the flow-matching gradient at the latent state, we keep the latent state anchored to the reasoning-conditioned target while the trajectory head learns to use it.

    \item \textbf{Efficient long-tail planning.}
    Our 2B model achieves an RFS of 8.0163 on WOD-E2E with a single serial VLM backbone pass and 103.2 ms per planning step, demonstrating that reasoning-enhanced planning can retain competitive performance under a low-latency inference profile.
\end{itemize}

%% file: sec/2_related_work.tex
\section{Related Work}
\label{sec:related}

\subsection{Reasoning in End-to-End Driving}

Representative end-to-end driving methods, such as UniAD and VAD, integrate perception and planning through geometric and motion supervision without explicit language reasoning~\cite{hu2023planning,jiang2023vad}.
Recent vision-language approaches introduce semantic reasoning to better connect scene understanding with driving decisions.
EMMA unifies diverse driving inputs and outputs in a text-based interface and incorporates explicit driving rationales into trajectory prediction~\cite{hwang2024emma}.
AutoVLA and AdaThinkDrive further explore adaptive reasoning, selectively invoking chain-of-thought reasoning according to scene complexity~\cite{zhou2026autovla,luo2025adathinkdrive}.
To strengthen the connection between reasoning and actual driving behavior, Alpamayo-R1 introduces Chain of Causation (CoC), which grounds explanations in the causal factors underlying driving decisions~\cite{wang2025alpamayo}.
While these approaches demonstrate the value of explicit reasoning, generating intermediate reasoning tokens can introduce substantial inference latency.

To improve efficiency, recent methods explore compact or latent representations of driving decisions.
DriveMA uses verifiable meta actions to connect high-level driving intentions with trajectory generation~\cite{zheng2026drivema}.
MindVLA-U1 incorporates driving intent into continuous action generation, while LCDrive and FutureX leverage latent world-model representations to support decision making~\cite{huang2026mindvla,tan2025latent,lin2025futurex}.
OneVL learns compact latent reasoning representations through auxiliary language reconstruction and future visual prediction, enabling parallel latent computation during inference~\cite{lu2026xiaomi}.
While these methods explore different ways to represent and perform reasoning efficiently, \methodname{} learns an action-facing decision state under privileged language reasoning and internally distills it into a fast path that operates from driving observations alone.

\subsection{Reasoning Distillation and Privileged Learning}

A complementary line of research investigates how information available only during training can improve models that operate without such information at inference.
In autonomous driving, Learning by Cheating demonstrates how a teacher with access to the ground-truth Bird's-Eye View can guide the training of a vision-based driving agent~\cite{chen2020learning}.
More recent approaches leverage language-model-derived supervision or representations to train models that avoid explicit reasoning at inference.
DiMA jointly trains a multimodal language model and a vision-based planner, transferring planning-related features from the language model to the planner while enriching shared scene representations through auxiliary tasks~\cite{hegde2025distilling}.
VLM-AD leverages VLM-generated reasoning annotations and structured action labels to supervise end-to-end driving planners through feature alignment and action classification tasks~\cite{xu2025vlmad}.
Orion-Lite distills planning features from a large VLA into a lightweight vision-only planner~\cite{gu2026orion}, while CritiqueDriveVLM aligns a CoT-free student's hidden states with a reasoning-conditioned teacher for driving question answering~\cite{liu2026critiquedrivevlm}.
Together, these approaches demonstrate how language-derived supervision and representations can improve driving-related planning and reasoning without requiring explicit reasoning generation at inference.

A related direction in language modeling seeks to preserve reasoning capabilities without explicitly generating intermediate reasoning steps.
Implicit CoT distills explicit reasoning into hidden representations, while CODI further explores self-distillation between explicit and implicit reasoning~\cite{deng2023implicit,shen2025codi}.
Building on reasoning internalization, \methodname{} transfers action-facing latent decision states between matched VLMs, enabling an observation-only policy to directly condition continuous trajectory generation on the transferred representation.

%% file: sec/3_methodology.tex
\section{Methodology}
\label{sec:method}

\subsection{Overview and Problem Formulation}
\label{sec:method_overview}

At each planning step, the model receives driving context $\mathbf{x}=(\mathbf{P}, \mathbf{V},\mathbf{s}_{\mathrm{ego}},\mathbf{c}_{\mathrm{nav}})$, comprising the system prompt, multi-view images, ego history, and navigation command, and predicts a future ego trajectory $\mathbf{y}$.
During training, each sample is associated with a ground-truth future trajectory $\mathbf{y}^{\star}$, an offline-generated and verified reasoning trace $\mathbf{r}$, and structured decision labels $\mathbf{z}$.
The reasoning trace is provided only to the training-time slow path, while $\mathbf{y}^{\star}$ and $\mathbf{z}$ serve as supervision; the deployed fast path receives only $\mathbf{x}$.

\begin{figure*}[t]
    \centering
    \includegraphics[width=\textwidth]{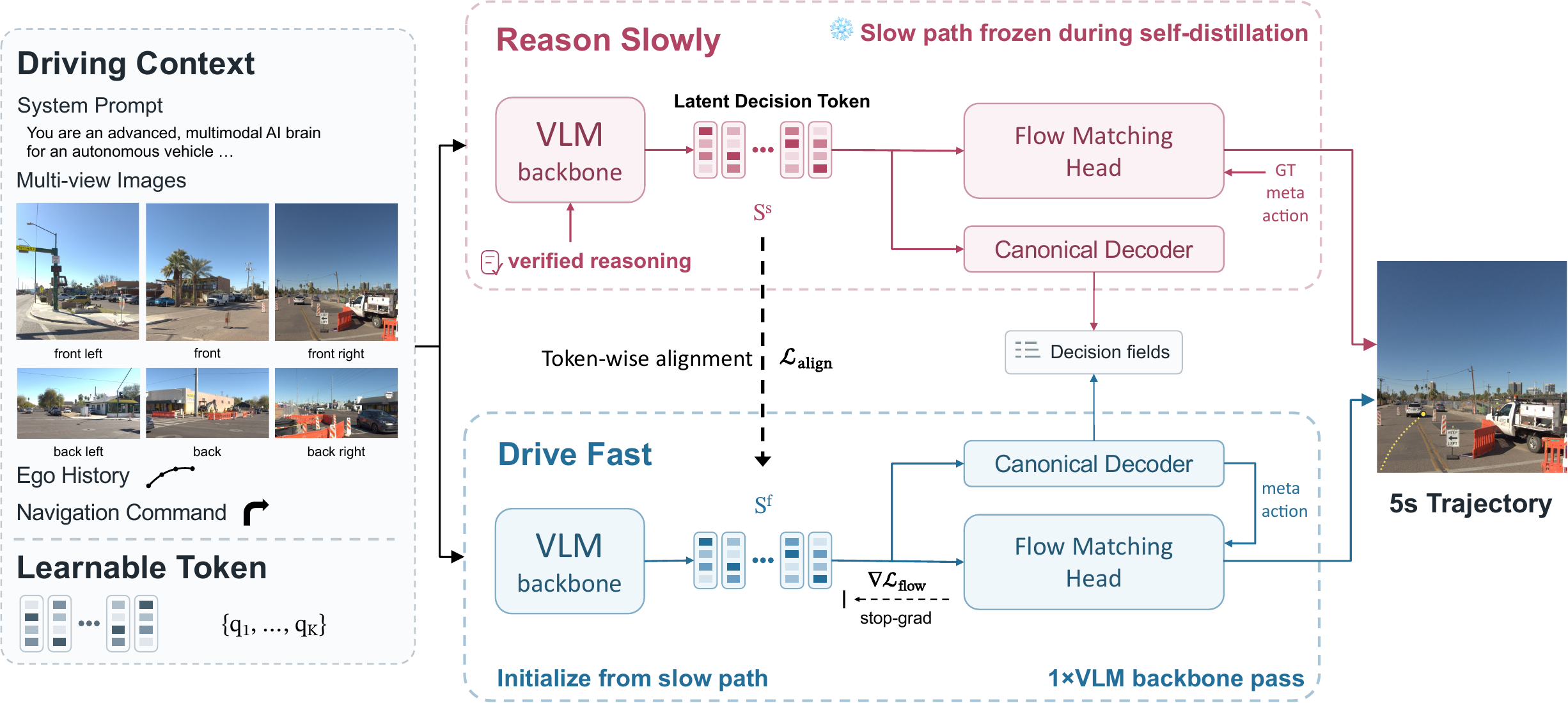}
    \caption{
    Overview of \methodname{}.
    The reasoning-conditioned slow path learns latent decision tokens from driving context and verified reasoning, and is then frozen to provide token-wise self-distillation targets for the fast path.
    The fast path receives only deployment-available driving inputs and recovers the latent decision state through alignment with the slow path.
    At deployment, a single VLM backbone pass produces the latent tokens, which are reused by the lightweight canonical decoder and flow-matching head for trajectory generation.
    }
    \label{fig:overview}
\end{figure*}

As illustrated in \cref{fig:overview}, \methodname{} first trains a slow path to form a reasoning-conditioned latent decision state, and then distills this state into a matched fast path that no longer receives the reasoning trace.
Both paths follow the same overall design: a VLM backbone produces $K$ latent decision tokens $\mathbf{S}\in\mathbb{R}^{K\times d}$, where $d$ denotes the backbone hidden dimension.
These tokens condition a small two-layer canonical decoder for structured decision supervision and a lightweight flow-matching head for trajectory generation.
The latent tokens form the shared action-facing representation between the two paths, allowing explicit reasoning to shape planning during training and subsequently be internalized by the fast path.

\subsection{Learning a Reasoning-Conditioned Decision State}
\label{sec:reasoning_compression}

\paragraph{Verified reasoning supervision.}
We obtain reasoning traces offline from an off-the-shelf VLM.
The generator receives multi-view temporal observations, ego history, navigation information, and a coarse maneuver-and-speed reference derived from the ground-truth future trajectory solely for constructing training-time supervision.
We structure each trace into perception, interaction, and decision, connecting visual evidence to relevant constraints and the intended behavior.

A separate VLM, independent of the reasoning generator, verifies each trace through two complementary tests.
The evidence test receives images and the trace, but not the reference behavior, and checks whether its claims are visually grounded.
The alignment test receives the trace and the reference behavior, but not the images, and checks their decision consistency.
We retain samples only when both tests pass.
From these samples, we construct canonical labels for the critical object, its position and behavior, the relevant rule, interaction risk, and scene condition, together with maneuver and speed labels derived from the logged trajectory.

\paragraph{Backbone-native decision tokens.}
We instantiate the latent decision state with $K$ learnable token embeddings $\mathbf{Q}=\{\mathbf{q}_1,\ldots,\mathbf{q}_K\}$ appended to the input sequence.
Given the driving context $\mathbf{x}$ and the reasoning trace $\mathbf{r}$, the slow path computes
\begin{equation}
    \mathbf{S}^{s}
    = \operatorname{Select}_{\mathbf{Q}}
      F_{\theta_s}\!\left([\mathbf{x};\mathbf{r};\mathbf{Q}]\right),
    \label{eq:slow_state}
\end{equation}
where $F_{\theta_s}$ denotes the VLM backbone and $\operatorname{Select}_{\mathbf{Q}}$ extracts the final-layer hidden states at the appended token positions.
The resulting $\mathbf{S}^{s}\in\mathbb{R}^{K\times d}$ forms the reasoning-conditioned latent decision state of the slow path.
The latent decision tokens are jointly supervised by trajectory prediction and structured decision prediction.
The trajectory head is conditioned on $\mathbf{S}^{s}$, numerical ego kinematics, and meta action, without directly accessing the remaining VLM hidden states.
This bottleneck encourages reasoning-dependent information relevant to planning to be captured in $\mathbf{S}^{s}$, which later serves as the target for self-distillation.

\paragraph{Trajectory supervision.}
We represent the five-second future motion as $H=10$ control steps at 0.5\,s intervals, with each step $\mathbf{u}_j=(a_j,\Delta\theta_j)$ specifying longitudinal acceleration and heading change.
We convert the ground-truth future trajectory into the corresponding normalized control sequence $\mathbf{u}^{\star}\in\mathbb{R}^{H\times 2}$.
Following conditional flow matching~\cite{lipman2022flow}, we sample $\mathbf{u}_0\sim\mathcal{N}(\mathbf{0},\mathbf{I})$ and $t\sim\mathcal{U}(0,1)$, and construct
\begin{equation}
    \mathbf{u}_t=(1-t)\mathbf{u}_0+t\mathbf{u}^{\star},
    \qquad
    \mathbf{v}^{\star}=\mathbf{u}^{\star}-\mathbf{u}_0.
    \label{eq:flow_interpolation}
\end{equation}
Conditioned on the slow-path latent state $\mathbf{S}^{s}$, ego kinematics $\mathbf{k}$, and ground-truth meta action $\mathbf{m}$ derived from the logged future trajectory, the flow head predicts
\begin{equation}
    \widehat{\mathbf{v}}^{s}
    = A_{\psi_s}\!\left(\mathbf{u}_t,t,\mathbf{S}^{s},\mathbf{k}, \mathbf{m}\right),
    \label{eq:slow_flow_velocity}
\end{equation}
and is trained with
\begin{equation}
    \mathcal{L}_{\mathrm{flow}}^{s}
    = \mathbb{E}\!\left[
        \left\|
            \widehat{\mathbf{v}}^{s}-\mathbf{v}^{\star}
        \right\|_{F}^{2}
      \right].
    \label{eq:slow_flow_loss}
\end{equation}
Starting from the current ego state, we integrate the predicted acceleration and heading changes with discrete vehicle dynamics to recover the future trajectory.

\paragraph{Structured decision supervision.}
A small two-layer canonical decoder $C_{\omega_s}$ autoregressively generates the structured decision labels $\mathbf{z}$ conditioned on $\mathbf{S}^{s}$.
We train it with teacher-forced cross-entropy on the value tokens only, excluding the fixed field names, yielding $\mathcal{L}_{\mathrm{can}}^{s}$.

\paragraph{Slow-path objective.}
The reasoning-conditioned slow path is jointly optimized for trajectory generation and structured decision prediction:
\begin{equation}
    \mathcal{L}_{\mathrm{slow}}
    = \mathcal{L}_{\mathrm{flow}}^{s}
    + \lambda_{\mathrm{can}}^{s}\mathcal{L}_{\mathrm{can}}^{s}.
    \label{eq:slow_objective}
\end{equation}
These complementary objectives encourage $\mathbf{S}^{s}$ to encode decision-relevant semantics while remaining directly useful for trajectory generation.

\subsection{Internal Self-Distillation}
\label{sec:self_distillation}

After learning the reasoning-conditioned state, we freeze the slow path and initialize a structurally matched fast path from its weights.
The fast path receives the same driving context and appends learnable token embeddings, but no longer receives the explicit reasoning trace $\mathbf{r}$:
\begin{equation}
    \mathbf{S}^{f}
    = \operatorname{Select}_{\mathbf{Q}}
      F_{\theta_f}\!\left([\mathbf{x};\mathbf{Q}]\right).
    \label{eq:fast_state}
\end{equation}
The external VLMs are used only to provide offline reasoning supervision, while the frozen slow path itself provides the latent target for the fast path.
We therefore call the transfer internal self-distillation.

\paragraph{Fixed-target latent alignment.}
For each training sample, we align the fast-path latent state $\mathbf{S}^{f}$ with the corresponding frozen slow-path state $\mathbf{S}^{s}$ using a token-wise cosine loss:
\begin{equation}
    \mathcal{L}_{\mathrm{align}}
    = \mathbb{E}\left[
        \frac{1}{K}\sum_{i=1}^{K}
        \left(
            1-
            \frac{
                \langle \mathbf{s}^{f}_i,\mathbf{s}^{s}_i\rangle
            }{
                \|\mathbf{s}^{f}_i\|_2
                \|\mathbf{s}^{s}_i\|_2
            }
        \right)
    \right].
    \label{eq:latent_alignment}
\end{equation}
This encourages the fast path to recover the reasoning-conditioned representation from driving inputs alone.
The fast path also receives canonical supervision $\mathcal{L}_{\mathrm{can}}^{f}$ using the same structured labels.

Training the fast path jointly optimizes representation transfer and trajectory prediction, but the two objectives play different roles.
The alignment and canonical losses shape the fast-path latent state toward the reasoning-conditioned representation, whereas the flow-matching loss trains the flow head to predict trajectories from this state.
Since the flow-matching loss would otherwise update both the latent representation and the flow head, we isolate its gradient to the flow head while leaving the forward computation unchanged:
\begin{equation}
    \widehat{\mathbf{v}}^{f}_{\mathrm{fw}}
    = A_{\psi_f}\!\left(
        \mathbf{u}_t,
        t,
        \operatorname{sg}(\mathbf{S}^{f}),
        \mathbf{k},
        \operatorname{sg}(\mathbf{\hat{m}})
    \right),
    \label{eq:gradient_firewall}
\end{equation}
where $\operatorname{sg}$ denotes stop-gradient, $\hat{m}$ is the meta action from canonical decoder, and $\mathrm{fw}$ indicates the gradient firewall.
The resulting flow loss updates the flow head but not the fast-path backbone or latent tokens, while the alignment and canonical objectives continue to optimize the latent state.

\paragraph{Fast-path objective.}
We optimize the fast path with
\begin{equation}
    \begin{aligned}
    \mathcal{L}_{\mathrm{fast}}
    ={}&\mathcal{L}_{\mathrm{flow}}^{f,\mathrm{fw}}
       +\lambda_{\mathrm{align}}\mathcal{L}_{\mathrm{align}}\\
      &+\lambda_{\mathrm{can}}^{f}\mathcal{L}_{\mathrm{can}}^{f}
       +\lambda_{\mathrm{cons}}\mathcal{L}_{\mathrm{cons}},
    \end{aligned}
    \label{eq:fast_objective}
\end{equation}
where $\mathcal{L}_{\mathrm{cons}}$ is an auxiliary loss that applies behavior-dependent penalties to the displacement and terminal speed of the predicted trajectory, using ground-truth longitudinal behavior labels, as detailed in the appendix.

\subsection{Rater-Feedback Refinement}
\label{sec:rater_optimization}

After self-distillation, we further refine the fast path using the official WOD-E2E Rater Feedback Score (RFS) as the reward.
For each driving context, we sample multiple trajectories from the stochastic flow policy and normalize their RFS rewards within the group to obtain relative advantages.
We then optimize the policy using a group-normalized policy-gradient objective with a KL penalty to a frozen copy of the pre-RL fast path~\cite{shao2024deepseekmath}:
\begin{equation}
    \mathcal{L}_{\mathrm{RL}}
    =
    -\mathcal{J}_{\mathrm{PG}}
    + \beta \mathcal{R}_{\mathrm{KL}},
    \label{eq:rl_objective}
\end{equation}
where $\mathcal{J}_{\mathrm{PG}}$ denotes the group-normalized policy-gradient objective and $\mathcal{R}_{\mathrm{KL}}$ regularizes deviations from the reference policy.

\subsection{Efficient Inference}
\label{sec:efficient_inference}

At inference, the fast path computes the latent decision state $\mathbf{S}^{f}$ from deployment-available inputs.
The canonical decoder first predicts the meta action condition from the latent state.
The flow head then integrates its learned velocity field from a fixed zero initial state using deterministic ODE integration, eliminating sampling variability during inference and enabling reproducible trajectory generation.
The latent state is computed once and reused throughout all flow steps, so trajectory refinement requires only repeated evaluations of the flow head.
Consequently, each planning step requires one serial VLM backbone evaluation, followed only by lightweight downstream computation.

%% file: sec/4_experiment.tex
\section{Experiments}
\label{sec:experiments}

\begin{table*}[t]
\centering
\caption{Comparison on the WOD-E2E test set.
Panel (a) reports overall planning performance and inference efficiency, while panel (b) reports category-wise RFS for methods with official benchmark results.
VLM passes count serial VLM backbone evaluations required to produce one planning output.
Latency is measured on a single NVIDIA RTX PRO 6000 Blackwell GPU with batch size 1 for methods with publicly available implementations; unavailable measurements are denoted by ``--''.
$\dagger$ indicates pass counts estimated from the published inference procedure, and $\ddagger$ indicates results reported in the corresponding paper without official category-wise scores.
Best results are shown in \textbf{bold} and second-best results are \underline{underlined}.}
\label{tab:main_results}

\small

\textbf{(a) Overall performance and efficiency}

\vspace{2pt}
\begin{tabular}{lccccccc}
\toprule
& \multicolumn{2}{c}{Model} & \multicolumn{2}{c}{Efficiency} & \multicolumn{3}{c}{Planning Performance} \\
\cmidrule(lr){2-3}
\cmidrule(lr){4-5}
\cmidrule(lr){6-8}
Method & Backbone & Params & VLM Passes $\downarrow$ & Latency (ms) $\downarrow$ & ADE@3s $\downarrow$ & ADE@5s $\downarrow$ & \textbf{RFS $\uparrow$} \\
\midrule
AutoVLA~\cite{zhou2026autovla} & Qwen2.5-VL & 3B & 45 & \underline{330.0 $\pm$ 0.2} & 1.3507 & 2.9580 & 7.5566 \\
HMVLM~\cite{wang2025hmvlm}$^\dagger$ & Qwen2.5-VL & 3B & 230 & -- & 1.3269 & 3.0715 & 7.7367 \\
Fast-dDrive~\cite{zhang2026fast} & Qwen2.5-VL & 3B & 82 & 873.0 $\pm$ 167.7 & 1.2541 & 2.9017 & 7.8227 \\
MindVLA-U1~\cite{huang2026mindvla}$^\ddagger$ & Qwen3-VL & 2B & \underline{2} & -- & \textbf{1.0900} & \underline{2.6600} & 7.8700 \\
Qwen-Drive-1.0-RL~\cite{zhou2026qwen}$^\ddagger$ & Qwen3.5 & 4B & 20 & 441.0 $\pm$ 29.7 & 1.1900 & 2.6700 & 7.9100 \\
Poutine~\cite{rowe2025poutine}$^\dagger$ & Qwen2.5-VL & 3B & 61 & -- & 1.2055 & 2.7419 & 7.9860 \\
DriveMA~\cite{zheng2026drivema} & Qwen3.5 & 2B & 76 & 582.3 $\pm$ 21.5 & 1.1631 & 2.6620 & \textbf{8.0748} \\
\rowcolor{gray!10}
\textbf{\methodname{}} & Qwen3-VL & 2B & \textbf{1} & \textbf{103.2 $\pm$ 0.8} & \underline{1.1609} & \textbf{2.6316} & \underline{8.0163} \\
\bottomrule
\end{tabular}

\vspace{8pt}

\textbf{(b) Category-wise RFS}

\vspace{2pt}
\resizebox{\textwidth}{!}{
\begin{tabular}{lccccccccccc}
\toprule
Method & Spotlight & Constr. & Inter. & Ped. & Cyclist & Multi-lane & Single-lane & Cut-in & Debris & Spec. Veh. & Others \\
\midrule
AutoVLA & 6.9436 & 7.9556 & 7.7112 & 7.5920 & 7.3208 & 7.5100 & 8.1450 & 7.5256 & 7.9074 & 7.6968 & 6.8151 \\
HMVLM & 6.7269 & \textbf{8.6663} & 7.9043 & 7.8578 & 7.3925 & 7.5607 & 8.3563 & 7.5826 & 7.8842 & 7.9710 & 7.2013 \\
Fast-dDrive & 6.6651 & 8.5264 & 7.8667 & 7.9066 & 7.4886 & 7.6583 & 8.3963 & 7.8691 & 7.8953 & \underline{8.2043} & 7.5725 \\
Poutine & 6.8929 & 8.3595 & \textbf{8.1356} & \underline{7.9529} & 7.8325 & 7.7789 & \textbf{8.6101} & \textbf{8.2588} & \underline{8.2043} & \textbf{8.2965} & 7.5235 \\
DriveMA & \textbf{7.2635} & \underline{8.5954} & \underline{8.1084} & \textbf{8.0550} & \underline{7.8931} & \underline{7.9524} & 8.4114 & \underline{8.2271} & \textbf{8.2806} & 8.1542 & \underline{7.8818} \\
\rowcolor{gray!10}
\textbf{\methodname{}} & \underline{7.1897} & 8.4547 & 7.9633 & 7.9332 & \textbf{7.9004} & \textbf{8.0872} & \underline{8.5561} & 7.9863 & 8.1256 & 8.0767 & \textbf{7.9070} \\
\bottomrule
\end{tabular}
}
\end{table*}

\subsection{Experimental Setup}
\label{sec:experimental_setup}

\paragraph{Dataset and metric.}
We evaluate \methodname{} on the Waymo Open Dataset for End-to-End Driving~\cite{xu2026wod}, which is curated for challenging long-tail driving scenarios.
We use Rater Feedback Score (RFS) as the primary planning metric, which evaluates predicted trajectories against three reference trajectories rated by human experts.
We also report average displacement error (ADE) at 3\,s and 5\,s relative to the highest-rated reference trajectory.
Unless otherwise stated, ablations are evaluated on 478 rater-labeled validation frames before RL, using the best-epoch checkpoint of every variant.
We focus on pre-RL comparisons because our primary contribution lies in reasoning internalization, and RL leaves only 62 validation frames for evaluation, making post-RL comparisons sensitive to sample variation.

\paragraph{Implementation details.}
The deployed model uses a 2B VLM backbone and $K=6$ latent decision tokens.
The future trajectory is represented by 10 acceleration and heading-change controls over a five-second horizon and generated with an eight-step flow solver.
For the rater-feedback refinement, we use 416 of the 478 rater-labeled validation frames for optimization and reserve the remaining 62 frames for evaluation.
Further optimization and data-processing details are provided in the appendix.

\paragraph{Inference efficiency.}
We measure the inference cost by the number of serial VLM backbone passes required to produce one planning output.
The initial prefill counts as one pass, and every subsequent autoregressive decoding step or diffusion refinement step counts as another; repeated evaluations of lightweight downstream heads using an already computed latent state are not counted as additional passes.
For methods whose exact pass counts are not explicitly reported, we estimate them from their published inference procedures and mark them with $\dagger$.

We further evaluate inference latency on a single RTX PRO 6000 with batch size 1 and bf16 precision.
All four methods with public checkpoints and RIDE are run on the same 230 frames of the WOD-E2E test split (30 for warm-up and 200 timed), using their released checkpoints in their standard deployment configurations. 
Latency is measured end-to-end, from decoded camera images in host memory to the final trajectory, and includes image preprocessing, prompt tokenization, and output parsing.
To avoid inflating the baselines’ latency, we apply the same
accuracy-preserving optimizations to every method. 
More details are provided in the appendix.

\begin{figure*}[t]
    \centering
    \includegraphics[width=\textwidth]{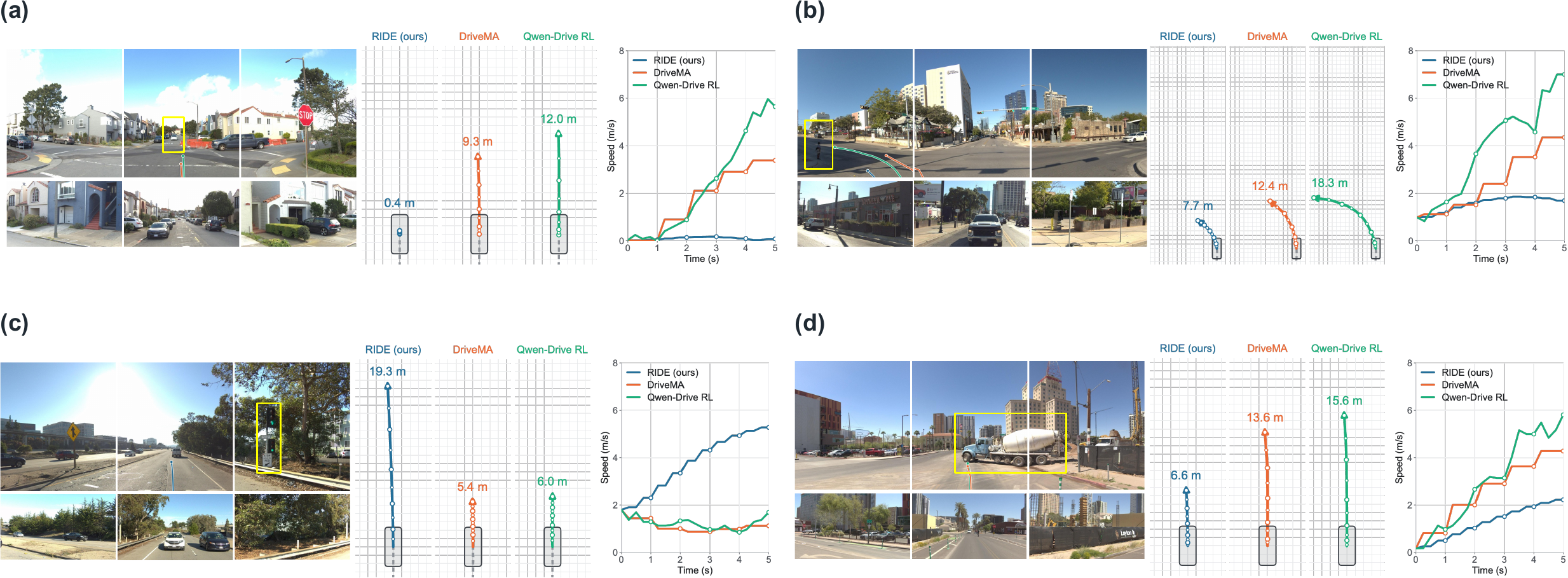}
    \caption{
    Qualitative comparison of \methodname{}, DriveMA, and Qwen-Drive-1.0-RL on the WOD-E2E test split.
    Each panel shows multi-view observations, predicted 5-second trajectories, and corresponding speed profiles, with annotated distances indicating planned travel.
    Yellow boxes highlight critical scene elements.
    (a) Construction blocks the ego lane, requiring the vehicle to wait for approaching traffic before using the opposing lane.
    (b) A pedestrian near the intended left-turn crossing calls for a cautious approach.
    (c) A green ramp signal permits prompt acceleration.
    (d) A concrete mixer truck obstructing the lane requires maintaining sufficient clearance.
    }
    \label{fig:qualitative}
\end{figure*}

\subsection{Driving Performance and Inference Efficiency}
\label{sec:main_results}

\Cref{tab:main_results} compares \methodname{} with recent VLA-based driving methods on the WOD-E2E test set in terms of both planning quality and inference efficiency.
As shown in \cref{tab:main_results}(a), \methodname{} achieves an RFS of 8.0163 with only one serial VLM backbone pass.
On a single RTX PRO 6000 with batch size 1, \methodname{} requires only $103.2 \pm 0.8$ ms per planning step, compared with $330.0 \pm 0.2$ ms for AutoVLA, $441.0 \pm 29.7$ ms for Qwen-Drive-1.0-RL, $582.3 \pm 21.5$ ms for DriveMA, and $873.0 \pm 167.7$ ms for Fast-dDrive.
The runtime breakdown further reflects this design: image preprocessing takes 2.6 ms, the single VLM backbone pass 97.4 ms, the canonical decoder 2.4 ms, and the flow-matching head 0.8 ms.
\methodname{} also obtains the lowest ADE@5s of 2.6316 and the second-lowest ADE@3s of 1.1609, indicating that the efficiency gain does not come at the expense of trajectory accuracy.
The category-wise results in \cref{tab:main_results}(b) further demonstrate strong performance across diverse long-tail scenarios.
Among methods with official category-wise scores, \methodname{} achieves the highest RFS on cyclist, multi-lane maneuver, and others, and the second-highest on spotlight and single-lane maneuver.
Overall, \methodname{} achieves a favorable trade-off between long-tail driving performance and inference efficiency, combining near-leading RFS with both the fewest serial backbone evaluations and the lowest measured latency among the compared implementations.

\subsection{Qualitative Comparison}

We qualitatively compare \methodname{} with DriveMA and Qwen-Drive-1.0-RL on the held-out WOD-E2E test split.
Since all three methods use the validation split for rater-feedback reinforcement learning, evaluating on the test split avoids overlap with the scenarios used for optimization.
\Cref{fig:qualitative} presents four representative long-tail scenarios, illustrating how the models respond to different scene constraints through their predicted trajectories and speed profiles.

In \cref{fig:qualitative}(a), the navigation command is to proceed straight, but a work zone blocks the ego lane.
All three models initially wait for a truck crossing the intersection.
However, an approaching vehicle in the opposing lane makes it necessary to wait before using that lane to bypass the construction.
While \methodname{} remains nearly stationary, advancing only 0.4\,m over five seconds, DriveMA and Qwen-Drive-1.0-RL resume accelerating and travel 9.3\,m and 12.0\,m, respectively.
A different interaction appears in \cref{fig:qualitative}(b), where a pedestrian stands near the crosswalk along the intended left-turn path.
\methodname{} maintains a low approach speed and preserves sufficient distance from the crossing, whereas DriveMA approaches the crosswalk and Qwen-Drive-1.0-RL proceeds beyond it at a substantially higher speed.
Importantly, the cautious behavior does not reflect a general tendency to avoid forward progress.
In \cref{fig:qualitative}(c), \methodname{} responds promptly to a green ramp signal, accelerating smoothly and traveling 19.3\,m, while both baselines continue creeping forward for only about 6\,m.
\cref{fig:qualitative}(d) shows a concrete mixer truck obstructing the ego lane.
\methodname{} maintains a cautious approach and leaves substantial clearance from the truck.

Together, these examples illustrate how \methodname{} adapts its driving behavior to different traffic constraints, yielding when necessary while making timely progress when conditions permit.

\subsection{Reasoning Supervision and Internalization}
\label{sec:reasoning_analysis}

We next investigate how reasoning supervision and representation transfer contribute to planning performance.
As shown in \cref{tab:reasoning_ablation}, replacing the full reasoning trace with a ground-truth-derived meta action, while retaining the same canonical supervision and distillation procedure, reduces RFS from 8.026 to 7.911, suggesting that the full reasoning carries useful information beyond coarse behavioral guidance.
Removing canonical decision supervision from both paths and setting the flow-matching head's meta action input to unknown reduces RFS to 7.969, highlighting the combined benefit of structured decision supervision and meta action conditioning.
For representation transfer, removing latent alignment lowers RFS to 7.713, while initializing the fast path independently of the reasoning-conditioned slow path results in 7.277, despite doubling the training epochs.
Without the gradient firewall, the flow-matching loss directly updates both the latent state and the action head, yielding a validation RFS of 7.970.
A directly trained baseline without teacher reasoning or distillation, but retaining canonical supervision and the same training budget, achieves an RFS of 7.840.
Finally, a planner trained with trajectory supervision alone achieves 7.793, illustrating the overall benefit of the proposed training framework.

Beyond component ablations, we evaluate how much of the reasoning-conditioned capability is retained by the fast path.
\Cref{tab:slow_fast} compares the distilled fast path with its frozen slow path counterpart under oracle-assisted reasoning.
Specifically, we regenerate the reasoning trace using a discrete meta action, consisting of a lateral maneuver and a longitudinal behavior, derived from the highest-rated reference trajectory.
This provides the slow path with privileged future information unavailable at deployment.
The slow path achieves an RFS of 8.079 under this condition.
Despite relying only on deployment-available inputs, the fast path comes within 0.053 RFS of the oracle-assisted slow path, showing that it can approach the planning performance of its reasoning-conditioned counterpart.

\begin{table}[t]
\centering
\caption{Analysis of reasoning supervision and representation transfer on the WOD-E2E validation set.}
\label{tab:reasoning_ablation}
\small
\begin{tabular}{lc}
\toprule
Training configuration & Val RFS $\uparrow$ \\
\midrule
\textbf{Full RIDE} & \textbf{8.026} \\
\midrule
\multicolumn{2}{l}{\textit{Reasoning and Decision Supervision}} \\
\quad Meta-action-only reasoning input & 7.911 \\
\quad No canonical supervision & 7.969 \\
\addlinespace[3pt]
\multicolumn{2}{l}{\textit{Representation Transfer}} \\
\quad Alignment-free transfer & 7.713 \\
\quad Independent fast-path initialization & 7.277 \\
\quad No gradient firewall & 7.970 \\
\addlinespace[3pt]
\multicolumn{2}{l}{\textit{Direct Training}} \\
\quad SFT w/ canonical supervision & 7.840 \\
\quad Trajectory-only SFT & 7.793 \\
\bottomrule
\end{tabular}
\end{table}

\begin{table}[t]
\centering
\caption{Distilled fast path vs. an oracle slow path on the WOD-E2E validation set.
The oracle slow path receives reasoning regenerated from the highest-rated reference trajectory. }
\label{tab:slow_fast}
\small
\begin{tabular}{lc}
\toprule
Inference setting & RFS $\uparrow$ \\
\midrule
Slow path + rater-best reasoning & 8.079 \\
Fast path & 8.026 \\
\bottomrule
\end{tabular}
\end{table}

%% file: sec/5_conclusion.tex
\section{Discussion and Conclusion}

\paragraph{Limitations.}
Our study has several limitations.
First, the WOD-E2E leaderboard contains additional methods with RFS higher than ours, but these entries had no publicly available implementation or corresponding technical paper at the time of writing.
We therefore restrict our comparisons to methods for which the model design, inference procedure, and reported results can be reliably established.
Second, our experiments focus on WOD-E2E due to the substantial computational cost of reasoning generation, distillation, and training.
We chose this benchmark because our central question concerns whether reasoning supervision can improve decision-making in challenging long-tail scenarios while remaining compatible with a tight inference budget, and WOD-E2E is designed to evaluate such cases.
Future training and evaluation using pseudo-simulation benchmarks such as NAVSIM~\cite{Dauner2024NEURIPS} and closed-loop environments such as Bench2Drive~\cite{jia2024bench} would provide a more comprehensive assessment of driving performance and generalization.
Third, we intentionally focus on a compact 2B model and do not perform an exhaustive hyperparameter search.
The limited hyperparameter exploration is primarily due to the computational cost of the full training pipeline, while the choice of model scale is also aligned with our focus on latency-constrained deployment.
We therefore do not claim that the reported training configuration is globally optimal.
Finally, our reasoning data construction relies on large offline VLMs for reasoning generation and verification, introducing substantial computational overhead during data preparation~\cite{qwen35blog, bai2025qwen3}.
Although these models are not required at inference, reducing the cost of reasoning supervision remains an important direction for future work.

\paragraph{Conclusion.}
We present \methodname{}, a framework for retaining the benefits of explicit reasoning without keeping reasoning itself on the deployment-time inference path.
\methodname{} first learns a latent decision state conditioned on verified reasoning and then internally distills this state into a fast path that recovers it from deployment-available inputs.
At inference, the resulting model requires only a single serial VLM backbone pass, followed by lightweight downstream computation for trajectory generation.
On WOD-E2E, our 2B model achieves an RFS of 8.0163 while substantially reducing both serial backbone passes and measured inference latency relative to existing reasoning-based driving models.
These results suggest that the decision-relevant benefits of explicit reasoning can be internalized during training and retained for long-tail driving without incurring sequential reasoning at deployment.

%% file: sec/X_suppl.tex
\clearpage
\setcounter{page}{1}
\maketitlesupplementary

\section{Implementation Details}
\label{app:implementation}

\subsection{Model Architecture}
\label{app:model_arch}

\paragraph{Backbone and inputs.}
We initialize \methodname{} with a publicly available driving-pretrained checkpoint built upon Qwen3-VL-2B-Instruct~\cite{li2026unidrivevla}.
This checkpoint is not pretrained on WOD-E2E.
The model processes six camera views (front, front-left, front-right, back-left, back-right, and back) at the current planning step, along with ego-motion history and a route-level navigation command.
The current images are resized and encoded using the Qwen3-VL visual preprocessing pipeline, yielding about 3,008 visual tokens per sample.
Ego history is supplied as a short textual motion summary.
The slow and fast paths share the same backbone architecture and input representation, except that the slow path additionally receives an offline-generated reasoning trace.

\paragraph{Latent decision tokens.}
We append $K=6$ learnable tokens to the VLM input sequence and extract their final-layer hidden states as $\mathbf S\in\mathbb R^{6\times 2048}$.
This small set of tokens serves as a compact interface between the VLM backbone and downstream planning modules, encouraging decision-relevant information to be concentrated in a fixed-size representation.
These special tokens are added to the vocabulary and appended to the end of every input sequence. Their embeddings are initialized to the mean of the existing token embeddings and fine-tuned with the backbone.
For trajectory generation, their hidden states are mean-pooled, normalized, and projected to a 512-dimensional conditioning vector.
The flow head does not directly access the remaining backbone hidden states.

\paragraph{Decision and trajectory heads.}
The canonical decoder contains two Transformer decoder layers with hidden dimension 512, eight attention heads, and feed-forward dimension 2048.
The speed meta-action consists of nine discrete behavior categories (keep speed, accelerate, pull away, hold stationary, decelerate slightly, decelerate strongly, decelerate to stop, creep forward, and stop), plus an additional unknown category used for conditioning dropout.
At inference, the canonical decoder stops after generating the speed meta-action, which conditions the trajectory head; the remaining fields can optionally be decoded for interpretability.
The flow-matching head projects the normalized control sequence to a 512-dimensional state and uses three residual FiLM blocks conditioned on the latent tokens, ego kinematics, flow time, and speed meta-action embedding.
Its output contains ten pairs of longitudinal acceleration and incremental heading change over a five-second horizon.

\begin{table}[t]
\centering
\caption{Key architectural specifications of \methodname{}.}
\label{tab:app_arch}
\small
\begin{tabular}{@{}p{0.43\columnwidth}p{0.50\columnwidth}@{}}
\toprule
Component & Configuration \\
\midrule
Vision-language backbone & Driving-pretrained Qwen3-VL-2B \\
Visual observations & Six current-frame cameras \\
Latent decision tokens & 6 tokens, dimension 2048 \\
Canonical decoder & 2 layers, width 512, 8 attention heads \\
Trajectory head & 3 residual FiLM blocks, width 512 \\
Control representation & $10\times 2$ (acceleration, heading change) \\
Flow solver at inference & 8 deterministic Euler steps \\
\bottomrule
\end{tabular}
\end{table}

\subsection{Training Configuration}
\label{app:train_config}

The slow path and fast path are trained on the same 44,896 WOD-E2E training samples for which the reasoning construction pipeline provides accepted traces; an additional 2,299 samples are reserved as a training-split holdout.
Both stages use distributed training on eight NVIDIA H800 GPUs, with per-device batch size one, gradient accumulation of 16, and an effective global batch size of 128.
The optimizer is AdamW with a backbone learning rate of $10^{-5}$ and a learning rate of $10^{-4}$ for the lightweight heads.
We use 600 warm-up steps followed by a multiplicative learning-rate decay of 0.9 every 2,000 steps, weight decay 0.01, and gradient clipping by value at 1.0.
The backbone is optimized with BF16 mixed precision and FP32 master weights, and gradient checkpointing is enabled.
The slow path is trained for 14 epochs; the fast-path stage runs for 6 epochs.

\begin{table*}[t]
\centering
\caption{Training configuration for the three stages. The RL procedure samples eight trajectories per context.}
\label{tab:app_train}
\small
\begin{tabular}{@{}p{0.19\textwidth}p{0.25\textwidth}p{0.24\textwidth}p{0.25\textwidth}@{}}
\toprule
Setting & Reasoning-conditioned slow path & Self-distilled fast path & Rater-feedback refinement \\
\midrule
Training examples & 44,896 & 44,896 & 416\\
Hardware & 8$\times$ H800 & 8$\times$ H800 & 1$\times$ H800 \\
Effective batch & 128 & 128 & 8 contexts $\times$ 8 trajectories \\
Optimizer & AdamW & AdamW & AdamW \\
Backbone learning rate & $1\times10^{-5}$ & $1\times10^{-5}$ & $5\times10^{-7}$ \\
Head learning rate & $1\times10^{-4}$ & $1\times10^{-4}$ & $5\times10^{-7}$ \\
Weight decay & 0.01 & 0.01 & 0.1 \\
LR schedule & Warm-up + step decay & Warm-up + step decay & Constant \\
Warm-up & 600 steps & 600 steps & None \\
Epochs run & 14 & 6 & 40 \\
Gradient clipping & Value: 1.0 & Value: 1.0 & Norm: 0.3 \\
Precision & BF16 mixed / FP32 master & BF16 mixed / FP32 master & BF16 mixed / FP32 master \\
Random seed & 42 & 42 & 42: data split; 0: frame ordering\\
\bottomrule
\end{tabular}
\end{table*}

\subsection{Losses and Gradient Routing}
\label{app:losses}

\paragraph{Supervised losses.}
The slow-path objective weights its conditional flow-matching loss and canonical cross-entropy loss by 1.0 and 0.5, respectively.
For fast-path distillation, the corresponding coefficients for flow matching, latent alignment, canonical prediction, and decision--trajectory consistency are 1.0, 1.0, 0.2, and 0.2.
The alignment loss is the mean token-wise cosine distance between the six fast-path latent tokens and their frozen slow-path counterparts, without an additional feature projection.
Canonical supervision uses teacher-forced cross-entropy on the serialized decision-field values, with tokens belonging to the \texttt{none} category assigned a relative weight of 0.25.
During supervised training, the ground-truth longitudinal condition is independently replaced with the \texttt{unknown} condition with probability 0.35.

\paragraph{Decision--trajectory consistency.}
The auxiliary consistency objective uses the ground-truth longitudinal behavior category.
We integrate the fast-path flow field for eight differentiable Euler steps from a zero control-space initialization to obtain predicted trajectory positions.
For acceleration and pull-away labels, we penalize displacement below 2\,m at the five-second endpoint; for holding, stopping, and creep-forward labels, we penalize terminal speed above 1\,m/s.
Other longitudinal behaviors incur no consistency penalty.

\paragraph{Gradient routing.}
During fast-path training, the gradient firewall detaches the latent decision state and decision-conditioning embedding from the flow-matching objective, preventing this loss from updating the upstream representation.
The alignment, canonical, and consistency losses remain differentiable with respect to the latent decision state.

\subsection{Rater-Feedback Refinement}
\label{app:rl_details}

After supervised distillation, we optimize the fast path using the official WOD-E2E Rater Feedback Score (RFS).
For each context, we generate $G=8$ stochastic trajectories and standardize their rewards within the group, $A_g=(r_g-\bar r)/(\operatorname{std}(r)+10^{-6})$.
Each trajectory is initialized from Gaussian noise in the normalized control space and generated using eight stochastic Euler steps, with additive Gaussian noise of standard deviation 0.05 at each step.
We optimize a group-normalized policy-gradient objective and a KL regularizer to a frozen reference copy of the pre-refinement fast path:
\begin{equation}
\mathcal L_{\mathrm{RL}}=-\mathcal J_{\mathrm{PG}}+\beta\mathcal R_{\mathrm{KL}},\qquad \beta=0.008.
\label{eq:app_rl}
\end{equation}
The policy-gradient term uses log-probabilities of the Gaussian transition kernels, while the KL term penalizes deviations from the reference kernels evaluated along the sampled trajectories.
Optimization uses AdamW at learning rate $5\times10^{-7}$, weight decay 0.1, and global gradient-norm clipping at 0.3.
The full vision-language backbone, latent tokens, and flow head remain trainable during this refinement.

\subsection{Deterministic Trajectory Generation}
\label{app:trajectory_infer}

The supervised trajectory target comprises ten controls $\mathbf u_j=(a_j,\Delta\theta_j)$, with $a_j$ denoting longitudinal acceleration and $\Delta\theta_j$ the heading increment over the next 0.5\,s.
These controls are standardized using $(\mu_a,\sigma_a)=(0.060,0.762)$ and $(\mu_{\Delta\theta},\sigma_{\Delta\theta})=(0,0.05)$.
At inference, the flow variable is initialized to $\boldsymbol\tau_0=\mathbf 0$ and integrated by eight Euler steps,
\begin{equation}
\boldsymbol\tau_{n+1}=\boldsymbol\tau_n+\tfrac18 A_{\psi}(\boldsymbol\tau_n,n/8,\mathbf{S^f},\mathbf{k},\mathbf{m}), \quad n=0,\ldots,7,
\label{eq:app_euler}
\end{equation}
where $\mathbf{m}$ is the decoded longitudinal meta-action, and the latent decision tokens are computed once and reused for every step.
After de-normalization, the controls are integrated from the current ego speed to form ten future trajectory points in the ego coordinate system.
The points are linearly interpolated from 2\,Hz to the 4\,Hz trajectory format required by the WOD-E2E evaluator.
This fixed initialization and greedy decision decoding eliminate stochastic sampling at inference.

\subsection{Ablation Evaluation Protocol}
\label{app:ablation_protocol}

The WOD-E2E validation split contains 479 evaluation cases.
We exclude one case because its segment in the released data lacks the preceding frames required to construct the input history, leaving 478 cases for evaluation.
Our primary ablations are conducted before RL refinement, as our main contribution concerns reasoning internalization, not reward-based optimization.
For RL refinement, we use 416 validation frames for optimization and reserve the remaining 62 for checkpoint selection.
The small size of this held-out subset makes comprehensive post-RL comparisons sensitive to variation across individual scenarios.
We therefore evaluate pre-RL ablations on all 478 valid frames and reserve test-set submissions for final model evaluation to minimize the risk of overfitting to the leaderboard.

\section{Reasoning Data Construction and Verification}
\label{app:reasoning_data}

\begin{figure*}[t]
    \centering
    \includegraphics[width=\textwidth]{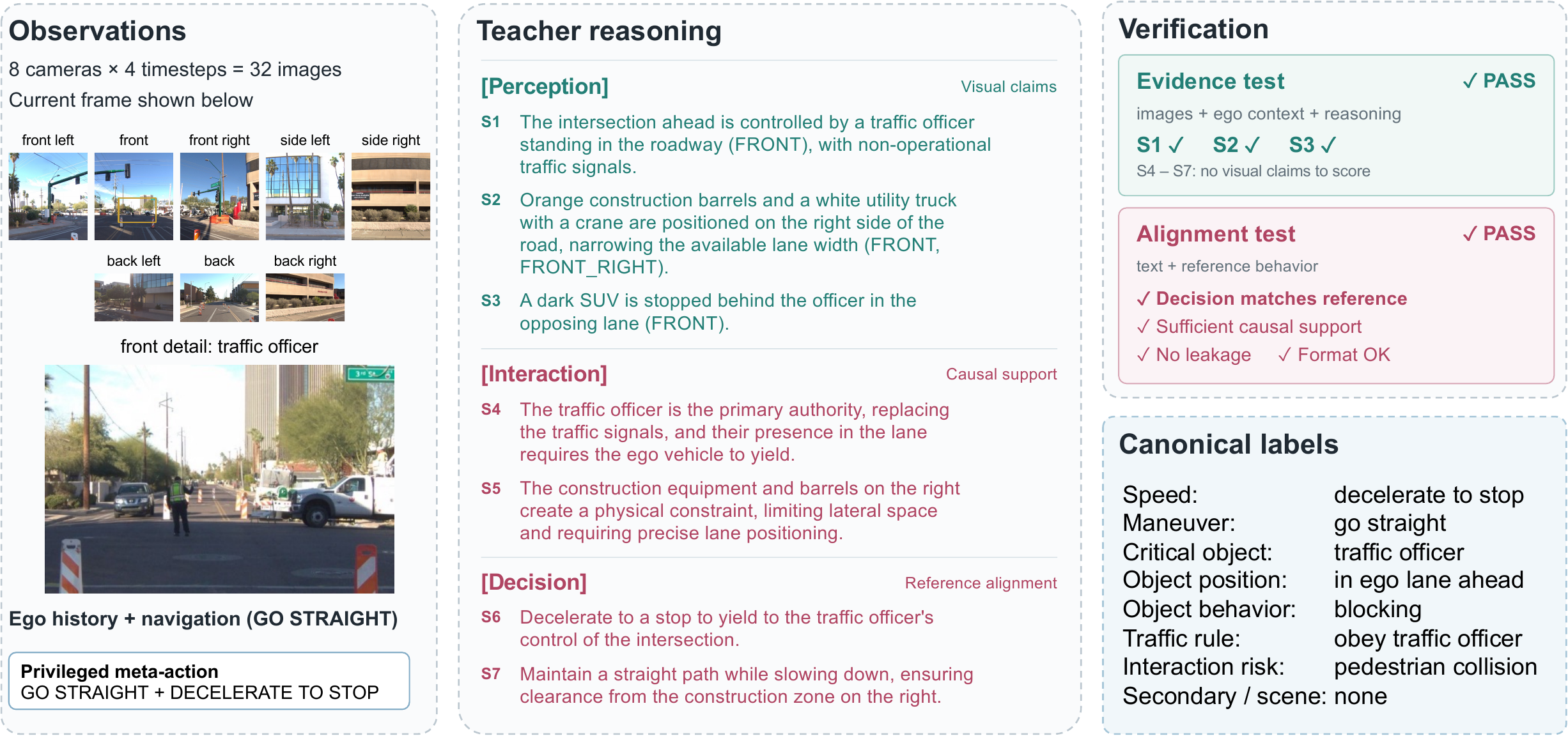}
    \caption{
    Illustration of the reasoning data construction and verification pipeline.
    Given multi-view temporal observations, ego history, navigation, and a privileged meta-action derived from the ground-truth trajectory, an offline VLM generates structured reasoning covering perception, interaction, and decision.
    Independent evidence and behavior-alignment checks assess visual grounding and consistency with the reference behavior before the reasoning trace is accepted.
    The verified reasoning is further associated with canonical decision labels for training.
    }
    \label{fig:app_reasoning_example}
\end{figure*}

\subsection{Decision-Point Sampling and Teacher Inputs}
\label{app:reasoning_inputs}

We construct the reasoning dataset from WOD-E2E, using the training split only.
The split contains 2,037 driving segments; we select decision frames with an available five-second future trajectory and a complete 1.5-second observation history.
We sample decision points every five frames (0.5\,s at 10\,Hz), yielding 77,387 candidate contexts.
For each context, the offline reasoning teacher receives 32 camera images, comprising eight surround views at four times: $t-1.5$, $t-1.0$, $t-0.5$, and $t$ seconds.
The images are ordered chronologically, and each timestamp contains the fixed sequence of front, front-left, front-right, side-left, side-right, back-left, back-right, and back views.
The teacher also receives a textual summary of recent ego motion, a 2\,Hz ego-history track, and a route-level navigation instruction.

\paragraph{Privileged behavioral condition.}
We derive a discrete reference meta-action from the logged future trajectory and provide this as a training-only condition for generating a decision-consistent reasoning trace.
The privileged meta-action describes a lateral maneuver (straight, turn, or lane change) and a longitudinal behavior (e.g., maintaining speed, accelerating, pulling away, or stopping), with a dedicated remain-stopped category.
The teacher is explicitly instructed to explain the visible evidence and not to mention the privileged reference in its output.

\subsection{Reasoning Generation}
\label{app:reasoning_generation}

We use Qwen3.5-397B-A17B as the offline reasoning generator, served with vLLM and four-way tensor parallelism~\cite{qwen35blog}.
Generation uses greedy decoding (temperature zero), with a maximum of 640 generated tokens.
Each trace contains three designated sections: \textit{Perception}, \textit{Interaction}, and \textit{Decision}.
The first summarizes observable factors, the second describes constraints imposed by critical agents and traffic rules, and the third states the intended maneuver and longitudinal behavior.
We generated a reasoning trace for each of the 77,387 candidate contexts and subsequently verified each trace for visual grounding and behavioral alignment.

\subsection{Evidence Verification, Alignment, and Repair}
\label{app:verification}

We audit the generated traces using two complementary checks based on Qwen3-VL-235B-A22B-Thinking~\cite{bai2025qwen3}.
The checks are run independently on the original candidates, with separate inputs and evaluation criteria.
Evidence verification receives the same 32 images as the teacher and the trace, but the discrete reference behavior is removed; it judges visual claims as supported, contradicted, or unverifiable, and flags contradicted claims that affect the driving decision.
Behavior alignment receives the reasoning text, ego context, and discrete reference meta-action without camera images; it checks whether the decision is consistent with the reference behavior and extracts canonical decision fields.
Samples are retained only after satisfying the applicable format, alignment, evidence, and label-validity checks.
We also remove sentences containing references to the side left or side right camera views to align the reasoning traces with the six-view input of our 2B model.

Candidates with contradictions enter a conditional repair branch rather than being discarded immediately.
The repair model, Qwen3-VL-235B-A22B-Thinking, receives the original trace, visual evidence, and the evidence-check verdicts, and rewrites unsupported statements.
The rewritten trace is then checked for visual grounding by the Qwen3.5-397B-A17B model, followed by another behavior-alignment verification before acceptance.
This procedure contributes 8,738 rewritten traces to the final training dataset.

\subsection{Canonical Decision Labels}
\label{app:canonical_data}

We encode each accepted reasoning trace into an eleven-field canonical decision record.
Scene-related fields (critical object, its location and behavior, corresponding secondary-object attributes, traffic rule, scene condition, and interaction risk) are extracted by the behavior-alignment verifier from a fixed vocabulary.
The final maneuver and longitudinal-speed fields are derived from the ground-truth future trajectory, and the speed field is further refined for near-stationary samples using a trajectory-based rule.
A value of \texttt{none} denotes an absent factor; the canonical loss downweights such values and is computed on the serialized field values.

\section{Inference Efficiency Benchmarking}
\label{app:efficiency}

\subsection{Environment and Measurement Protocol}
\label{app:latency_protocol}

We benchmark inference on a single NVIDIA RTX PRO 6000 Blackwell Max-Q Workstation Edition GPU, using batch size 1 and bf16 precision for VLM backbone execution.
All methods are evaluated on the same 230 input frames from the WOD-E2E test split: the first 30 frames are used for warm-up and the remaining 200 for timed measurements.
For each frame, timing begins after JPEG decoding, with camera images already resident in host memory, and ends after the final trajectory has been transferred to host memory and converted to the required prediction format.
The timed region includes input resizing, normalization, tokenization, host-to-device transfers, network evaluation, output decoding, and trajectory post-processing, but excludes disk reads, JPEG decoding, checkpoint loading, and graph capture.
We use host-side high-resolution timing with explicit CUDA synchronization at the measurement boundaries.
Reported means and standard deviations describe variation across the 200 timed frames in each benchmark run.

\subsection{Baseline Inference Configurations}
\label{app:baseline_infer}

The benchmark uses released inference implementations and model checkpoints, with accuracy-preserving optimizations applied to each measured method.
These include CUDA graphs, optimized attention kernels, cached decoding states where supported, and equivalent GPU preprocessing.
We do not use weight quantization.
For latency benchmarking, we use publicly released checkpoints: AutoVLA (AutoVLA\_PDMS\_89 from Zewei-Zhou/AutoVLA), DriveMA (zwc2003/DriveMA-2B), Qwen-Drive-1.0-RL (Qwen/Qwen-Drive-1.0-4B) with its planner-rl expert in reasoning\_planning mode, and Fast-dDrive (Efficient-Large-Model/Fast-dDrive).
The AutoVLA checkpoint is trained on NAVSIM and evaluated zero-shot on WOD-E2E, with no explicit CoT triggered on the 200 timed frames.
DriveMA uses its released vLLM inference pipeline with two sequential generation turns and prefix caching, while Qwen-Drive additionally invokes a dedicated planning expert after language-model decoding.
Fast-dDrive adopts block-diffusion generation, where serial model evaluations correspond to iterative block refinement.
We verify that inference optimizations preserve the predictions of the original implementations and report latency only for configurations that pass this check.

The backbone-pass counts reflect the executed decoding procedures and are not themselves a normalized measure of floating-point operations.
For instance, Qwen-Drive-1.0-RL also evaluates a separate planning expert ten times, while DriveMA benefits from prefix caching in its second generation turn.
We therefore present measured latency alongside serial backbone evaluations to compare inference efficiency under a common hardware protocol.

\subsection{Latency Results and Runtime Breakdown}
\label{app:latency_breakdown}

Table~\ref{tab:app_latency_stats} reports the frame-level latency distribution for the methods with locally reproducible inference paths.
The result for \methodname{} includes one vision-language backbone evaluation, speed-condition decoding, and the complete eight-step flow integration.

\begin{table}[t]
\centering
\caption{End-to-end inference latency in milliseconds on a single RTX PRO 6000 Blackwell GPU (200 timed frames; lower is better).}
\label{tab:app_latency_stats}
\small
\begin{tabular}{lrrr}
\toprule
Method & Mean $\pm$ SD & Median & P95 \\
\midrule
\methodname{} & \textbf{$103.2\pm0.8$} & 102.9 & 104.7 \\
AutoVLA & $330.0\pm0.2$ & 330.1 & 330.4 \\
Qwen-Drive-1.0-RL & $441.0\pm29.7$ & 435.6 & 494.6 \\
DriveMA & $582.3\pm21.5$ & 579.6 & 625.8 \\
Fast-dDrive & $873.0\pm167.7$ & 848.1 & 1219.7 \\
\bottomrule
\end{tabular}
\end{table}

\begin{table}[t]
\centering
\caption{Measured component-level latency of \methodname{} on the same benchmark frames. Input preprocessing includes image processing, tokenization, and host-to-device transfers.}
\label{tab:app_latency_components}
\small
\begin{tabular}{@{}p{0.65\columnwidth}r@{}}
\toprule
Component & Mean latency (ms) \\
\midrule
Input preprocessing & 2.6 \\
Single VLM backbone evaluation & 97.4 \\
Speed-condition decoder & 2.4 \\
Eight-step flow + trajectory integration & 0.8 \\
\midrule
End-to-end total & \textbf{103.2} \\
\bottomrule
\end{tabular}
\end{table}

The backbone accounts for approximately 94\% of the total runtime; the lightweight decision and trajectory heads together require about 3.2\,ms.
The component-wise numbers are rounded and the end-to-end total also includes final trajectory interpolation and timer boundaries.

\section{Additional Ablation Study}
\label{app:additional_analysis}

\begin{figure*}[t]
    \centering
    \includegraphics[width=\textwidth]{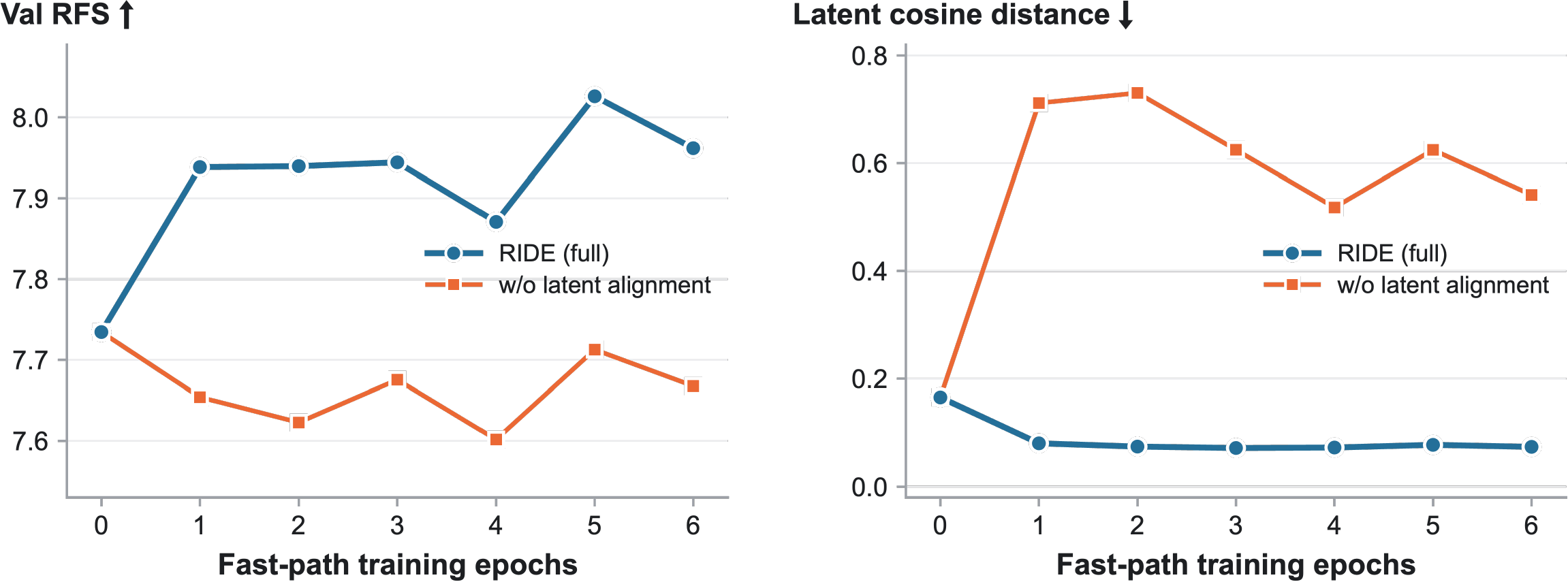}
    \caption{
    Effect of latent alignment during fast-path self-distillation.
    Both variants share the same slow-path initialization and training configuration, differing only in the alignment objective.
    Left: validation RFS across training epochs on the 478-frame WOD-E2E validation set.
    Right: mean token-wise cosine distance between fast-path and frozen slow-path latent states, evaluated on 2,299 held-out training samples.
    Latent alignment maintains closer correspondence with the reasoning-conditioned representation and consistently improves planning performance.
    }
    \label{fig:app_alignment_dynamics}
\end{figure*}

\subsection{Effect of Latent Alignment}
\label{app:alignment_analysis}

To further understand the role of latent alignment, we compare two fast-path training runs initialized from the same frozen slow-path model, differing only in whether the alignment loss is applied.
Figure~\ref{fig:app_alignment_dynamics} (left) shows validation RFS across six training epochs.
The model trained with alignment consistently outperforms its counterpart without alignment, achieving an RFS of 8.026 compared with 7.713.
This performance gap persists across all training epochs, indicating that the benefit of alignment is not limited to a particular checkpoint.
Without alignment, fast-path training even reduces RFS below that of the slow-path-initialized model before fast-path training: 7.734.
We also measure the mean token-wise cosine distance between the fast-path latent tokens and their frozen slow-path targets on 2,299 held-out training samples.
As shown in Fig.~\ref{fig:app_alignment_dynamics} (right), both models start from the same representation distance before fast-path training.
With alignment, the distance quickly decreases and remains low throughout training, whereas removing the alignment loss leads to substantially larger discrepancies.
Together, these observations show that explicit latent alignment helps preserve correspondence with the reasoning-conditioned slow-path representation and is associated with consistently stronger planning performance.

\subsection{Effect of Latent Token Count}
\label{app:token_ablation}

We investigate how the number of latent decision tokens $K$ affects planning performance.
As shown in \cref{tab:app_token_ablation}, $K=6$ achieves the highest RFS among the evaluated configurations, reaching 8.026 before RL refinement and 8.362 afterward.
These results support our choice of $K=6$, which we use in all other experiments.

\begin{table}[t]
\centering
\caption{Effect of latent decision token count $K$ on WOD-E2E.
Pre-RL RFS is evaluated on 478 validation frames, while post-RL RFS is evaluated on the 62-frame held-out validation subset.}
\label{tab:app_token_ablation}
\small
\begin{tabular}{ccc}
\toprule
$K$ & Pre-RL RFS $\uparrow$ & Post-RL RFS $\uparrow$ \\
\midrule
2 & 7.908 & 8.098 \\
4 & 7.923 & 8.165 \\
6 & \textbf{8.026} & \textbf{8.362} \\
8 & 7.941 & 8.209 \\
\bottomrule
\end{tabular}
\end{table}

\subsection{Reasoning Reconstruction vs. Latent Alignment}
\label{sec:reasoning_reconstruction}

To examine whether explicit reasoning reconstruction can replace latent alignment, we introduce a baseline that uses the same slow-path checkpoint, fast-path architecture, and training configuration as RIDE, replacing the latent alignment objective with reasoning reconstruction.
Specifically, a training-only two-layer Transformer decoder cross-attends exclusively to the six latent tokens and reconstructs the teacher's reasoning traces using teacher-forced cross-entropy.
The reconstruction loss is weighted by a coefficient of 1.0, while all other loss terms and optimization settings remain unchanged.
The decoder is discarded after training, preserving the same inference architecture and latency as RIDE.
The reconstruction baseline achieves a peak pre-RL validation RFS of 7.638 on 478 frames and a post-RL RFS of 7.779 on the 62-frame held-out subset.
Under this training configuration, direct latent alignment provides a more effective transfer signal than reconstructing the teacher's reasoning text.

\begin{figure*}[t]
    \centering
    \includegraphics[width=\textwidth]{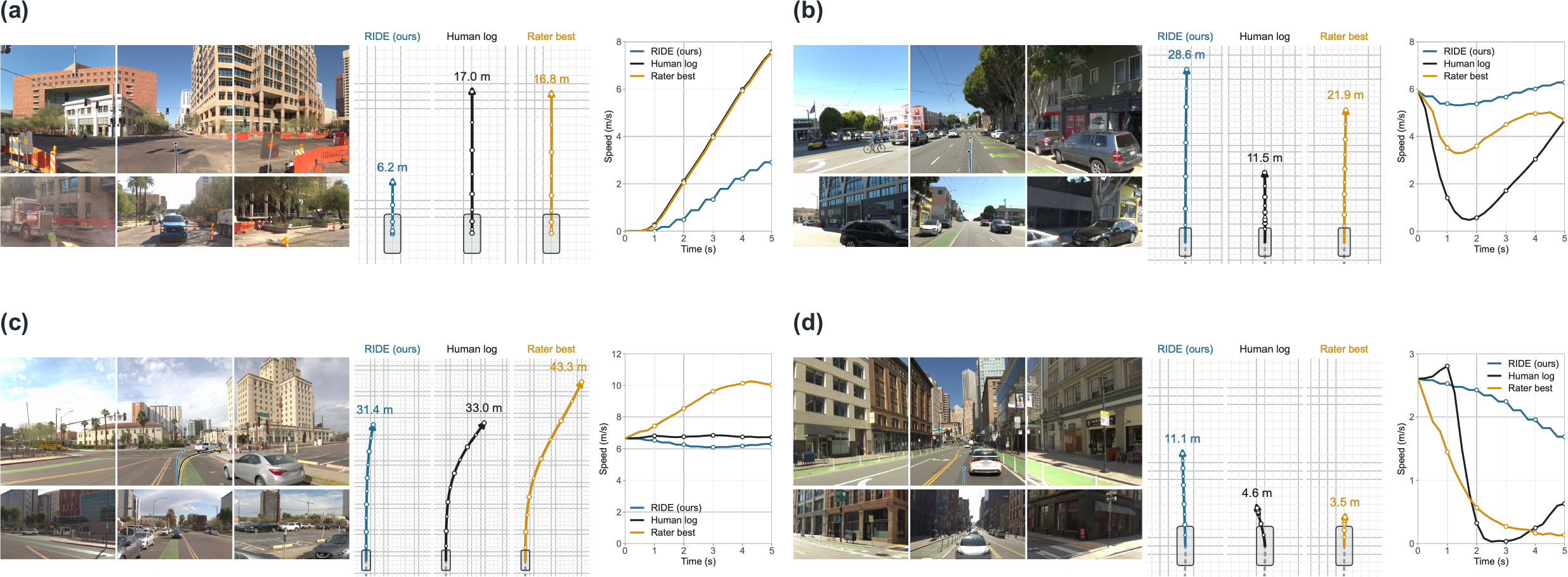}
    \caption{
    Illustrative failure cases of \methodname{} before rater-feedback refinement.
    Each panel compares predicted five-second trajectories and speed profiles with the human driving log and the highest-rated reference trajectory.
    (a) Hesitant acceleration at a green-light intersection with construction barriers.
    (b) Insufficient deceleration for a cyclist crossing ahead.
    (c) Lateral trajectory deviation from the reference paths at an intersection.
    (d) Failure to stop behind a slowing lead vehicle.
    }
    \label{fig:app_failure_cases}
\end{figure*}

\subsection{Post-RL Ablation Results}
\label{app:post_rl_ablation}

\begin{table}[t]
\centering
\caption{Post-RL ablation results on the 62-frame WOD-E2E validation subset reserved for checkpoint selection. 
All variants undergo the same rater-feedback refinement procedure.}
\label{tab:app_post_rl_ablation}
\small
\begin{tabular}{lc}
\toprule
Training configuration & Post-RL RFS $\uparrow$ \\
\midrule
\textbf{Full RIDE} & \textbf{8.362} \\
\midrule
\multicolumn{2}{l}{\textit{Reasoning and Decision Supervision}} \\
\quad Meta-action-only reasoning input & 8.223 \\
\quad No canonical supervision & 8.119 \\
\addlinespace[3pt]
\multicolumn{2}{l}{\textit{Representation Transfer}} \\
\quad Alignment-free transfer & 8.146 \\
\quad Independent fast-path initialization & 8.082 \\
\quad No gradient firewall & 8.194 \\
\addlinespace[3pt]
\multicolumn{2}{l}{\textit{Direct Training}} \\
\quad SFT w/ canonical supervision & 7.980 \\
\quad Trajectory-only SFT & 7.995 \\

\bottomrule
\end{tabular}
\end{table}

We further examine whether the benefits of reasoning internalization persist after rater-feedback refinement.
As shown in \cref{tab:app_post_rl_ablation}, \methodname{} achieves an RFS of 8.362, outperforming all evaluated variants.
Replacing the reasoning trace with meta action reduces RFS to 8.223.
Removing canonical supervision, latent alignment, or the gradient firewall reduces RFS to 8.119, 8.146, and 8.194, respectively, while independent fast-path initialization yields 8.082.
SFT with canonical supervision reaches 7.980, while trajectory-only training achieves 7.995.
Given the limited evaluation subset and its use for checkpoint selection, we regard these results as supplementary evidence instead of conclusive estimates of generalization.

\section{Failure Mode Analysis}
\label{app:additional_qualitative}

Figure~\ref{fig:app_failure_cases} presents four illustrative failure cases of \methodname{} on the WOD-E2E validation split, comparing its predicted trajectories with human driving logs and the highest-rated reference trajectories.
We use the fast-path checkpoint before rater-feedback refinement, as the 62-frame post-RL holdout offers limited coverage for failure analysis, while the test split does not provide the rater-best references needed for this comparison.

These examples reveal distinct limitations in driving behavior.
In Fig.~\ref{fig:app_failure_cases}(a), \methodname{} advances only 6.2\,m through a construction-affected intersection despite a green signal, compared with approximately 17\,m for both references, illustrating overly conservative behavior in work zones.
In contrast, Figs.~\ref{fig:app_failure_cases}(b) and (d) show insufficient deceleration: the model advances too far when encountering a crossing cyclist or a slowing lead vehicle.
Figure~\ref{fig:app_failure_cases}(c) illustrates a trajectory geometry mismatch, where \methodname{} maintains a plausible speed profile but deviates laterally from both the human log and the highest-rated reference trajectory.